\documentclass[a4paper,runningheads,orivec]{llncs}
\usepackage[T1]{fontenc}
\usepackage{booktabs}
\usepackage[nofontspec]{newtxtext}
\usepackage[varvw]{newtxmath}

\usepackage{graphicx}
\usepackage{placeins}
\usepackage[hidelinks]{hyperref}

\newcommand{\ShortEffectCI}{\ensuremath{[+3.00,+16.67]}}

\begin{document}
\title{\texorpdfstring{SHSE: Short-Horizon Planning\\with Long-Horizon Guidance\\in Hierarchical World Models}{SHSE: Short-Horizon Planning with Long-Horizon Guidance in Hierarchical World Models}}
\hypersetup{pdftitle={SHSE: Short-Horizon Planning with Long-Horizon Guidance in Hierarchical World Models},
  pdfauthor={Guojie Wang, Haitao Wang, Guowei Zou, Hejun Wu}}
\titlerunning{SHSE: Short-Horizon Planning with Long-Horizon Guidance}
\author{Guojie Wang \and Haitao Wang \and Guowei Zou \and
Hejun Wu\thanks{Corresponding author: Hejun Wu (\email{wuhejun@mail.sysu.edu.cn}).}}
\authorrunning{G. Wang et al.}
\institute{Sun Yat-sen University, Guangzhou, China\\
\email{wanggj25@mail2.sysu.edu.cn, wanght76@mail.sysu.edu.cn}\\
\email{zougw@mail2.sysu.edu.cn, wuhejun@mail.sysu.edu.cn}}
\maketitle

\begin{abstract}
In long-horizon tasks, an overarching goal can remain stable while the path
toward it is revised during execution. An action with limited immediate
progress may prepare a later step, yet replanning can replace the continuation
on which its value depends. We study how intermediate planning should
coordinate its reliance on predicted continuations with selecting the next
executable action in hierarchical world models. We propose Short-Horizon
Subgoal Execution (SHSE), a training-free method that focuses intermediate
search on the next executable segment while preserving upper-level goal
guidance. SHSE optimizes one latent macro-action, scores its predicted endpoint
against a high-level subgoal via dense upper-level projection, and delegates
physical execution to the existing low-level controller. Planning length and
goal updating are specified separately, supporting persistent and refreshed
targets within one interface. Using frozen H-JEPA models, SHSE achieves
positive success-rate gains over the locally reproduced native baseline on
two visual navigation benchmarks: persistent SHSE improves success by
4.67 percentage points on Visual AntMaze and 4.00 points on FourRoom, while
refreshed SHSE improves success by 4.00 and 5.33 points, respectively. These 
results highlight the importance of coordinating short-horizon execution with 
long-horizon guidance in hierarchical world models.
\end{abstract}

\section{Introduction}

In long-horizon tasks, an overarching goal can remain stable while the path
toward it must be continually revised during execution~\cite{hjepa,hwm}.
Hierarchical planning uses high-level subgoals to provide direction, yet
knowing the direction does not make the immediate next action obvious. An
action that yields little immediate progress may be preparing a critical later
step; however, if new observations prompt replanning and alter the
continuation, the intended value of such preparation may be undermined. When
future plans remain subject to change, how should intermediate planning
coordinate its reliance on predicted continuations with the need to select the
next executable action?

In hierarchical world models that plan several action segments ahead but
execute only the first before replanning, the current choice is evaluated
jointly with a predicted continuation~\cite{hjepa,hwm}. That continuation can
justify an initially unproductive action by anticipating what it will enable
later. Yet new observations may lead the planner to choose a different
continuation, even when the high-level goal remains unchanged. The expected
benefit of the current action therefore depends partly on future choices that
the agent has not committed to executing.

We propose \emph{Short-Horizon Subgoal Execution} (SHSE) to reduce this
dependence while preserving long-horizon guidance. SHSE focuses planning on
the next executable segment and evaluates its predicted outcome against a
high-level subgoal, without jointly optimizing a subsequent continuation.
This keeps the current choice directed toward a longer-term objective while
allowing the route to be revised as new observations arrive. The planning
horizon and subgoal update schedule are specified separately, so shortening
the immediate plan does not require changing its guiding target. SHSE uses
the existing world model and controller without retraining.

We conduct full-task evaluations on Visual AntMaze, FourRoom, and Push-T,
reporting positive point gains in navigation. We further design controlled 
experiments on AntMaze to investigate the planning interface and execution 
schedule. Shared-state and shared-prefix interventions quantify the local 
effect of retaining continuations relative to native refresh, while a fixed-target 
replanning control tests its additional value over the same remaining execution window.

Our main contributions are summarized as follows:
\begin{enumerate}
  \item We propose Short-Horizon Subgoal Execution (SHSE), a training-free planning 
  framework that coordinates short-horizon execution with long-horizon guidance. SHSE 
  separates the horizon of intermediate optimization from the high-level target update 
  schedule, enabling the planner to focus on the next executable segment while preserving 
  long-term goal direction as execution evolves 
  (Section~\ref{sec:method}).
  \item We conduct extensive evaluations across visual navigation and manipulation tasks. 
  Through controlled comparisons and continuation diagnostics, we investigate the contributions 
  of planning horizon and goal guidance, and provide empirical evidence of how continuation 
  replacement affects local execution progress 
  (Section~\ref{sec:experiments}).
\end{enumerate}

Code is available at \href{https://github.com/suooous/SHSE}{https://github.com/suooous/SHSE}.

\section{Related Work}
\textit{Hierarchical World Models and Frozen-Model Planners.}
HWM combines high-level subgoals with receding-horizon low-level planning
in a shared latent space~\cite{hwm}. H-JEPA uses level-specific spaces with
upper-level goal costs and temporal decomposition~\cite{hjepa}. SHSE reuses
its encoders and solvers to evaluate short executable segments against
high-level subgoals, with a separate target update schedule.
WARP-JEPA freezes H-JEPA but trains trajectory proposers through model costs
and best-of-$K$ behavior cloning~\cite{warp}. Candidate selection replaces
iterative search in supported calls, with gradient fallback at unconditioned
episode tails. SHSE retains test-time AdamW search and introduces no planner
training.

\textit{Subgoals, Timing, and Execution.}
Options formalize temporal abstraction~\cite{options}; HIRO and HAC learn
goal-conditioned hierarchies~\cite{hac,hiro}, HiTS specifies target
timing~\cite{hits}, and Director learns latent manager goals~\cite{director}.
Mind the Gap constrains macro-action search around training actions in Hi-LeWM
and examines execution timing and staged commitment through an episode-start
waypoint sequence~\cite{gap}. SHSE reoptimizes a short action segment within a
bounded target window; its shared-prefix intervention measures the local effect
of retaining an original continuation request. Its local-waypoint
control uses the current native plan, retaining indirect upper-level guidance.
Diffusion Policy executes learned action sequences with receding-horizon
control~\cite{diffusion}.
D$^2$PPO improves diffusion-policy representations through dispersive
regularization and policy-gradient fine-tuning~\cite{d2ppo}. OGPO combines
one-step action generation with representation spreading and online policy
optimization~\cite{ogpo}. Its one step concerns generative sampling;
SHSE's concerns the planning horizon before execution feedback.
Unlike generic receding-horizon MPC, SHSE specifies an intermediate latent
solve route inside a frozen predictive hierarchy, preserving upper-level goal
semantics while retaining explicit intermediate planning.

\textit{Predictive Representations and Control.}
I-JEPA and V-JEPA learn predictive visual features~\cite{ijepa,vjepa}.
Action-conditioned latent planning appears in V-JEPA~2, DINO-WM, and
LeWorldModel~\cite{vjepa2,lewm,dinowm}. Visual Foresight, PlaNet, and PETS
optimize actions through predictions~\cite{pets,foresight,planet}. Dreamer,
TD-MPC2, and MBPO combine models with learned
behavior~\cite{dreamer,tdmpc2,mbpo}.

\section{Short-Horizon Subgoal Execution}
\label{sec:method}

SHSE aligns intermediate planning with the next executable segment, evaluates 
its predicted outcome against a high-level subgoal, and separates local route 
replanning from high-level target updates. Section~\ref{sec:theory} develops 
this planning and execution process. Section~\ref{sec:instantiation} explains 
how it connects to an existing hierarchical world model and how targets are 
maintained or refreshed. Table~\ref{tab:notation} summarizes the notation.

\begin{table}[!htbp]
\centering\small
\caption{Notation used in the method. Planning steps denote action segments;
physical steps denote individual environment interactions.}
\label{tab:notation}
\begin{tabular}{@{}lp{0.73\linewidth}@{}}
\toprule
Symbol & Meaning\\
\midrule
$z_t$ & Latent state encoded from the current observation.\\
$u_t$, $\mathbf v$ & Next action segment and its predicted continuation.\\
$F$, $\hat z_{t+1}$ & Segment dynamics predictor and predicted endpoint.\\
$E$, $g_t$ & Mapping into the high-level goal space and current subgoal.\\
$\mathcal L_H$ & Cost of a predicted sequence with planning horizon $H$.\\
$H$, $k$ & Number of segments planned and executed before feedback.\\
$\hat y_{\rm plan}$, $\hat y_{\rm keep}$ & Predicted final goal-space states before execution and after observing the midpoint while retaining the original continuation.\\
$\hat y_{\rm new}$, $y_{\rm real}$ & Predicted final state after replanning and realized final state, both in goal space.\\
$\Pi$ & Dense projection of current and predicted states into goal space.\\
$T_g$, $D$ & Target refresh interval and current execution-window deadline, measured in physical steps.\\
\bottomrule
\end{tabular}
\end{table}

\subsection{Planning and Execution under Revisable Continuations}
\label{sec:theory}

\paragraph{Why the Continuation Matters.}
A hierarchical planner that plans $H$ segments but executes only $k<H$
before receiving feedback evaluates its current choice together with a
replaceable continuation. For one executed segment ($k=1$),
\begin{equation}
 (u_t^{\rm multi},\mathbf v)
 \approx \mathop{\arg\min}_{u,\mathbf v}
 \mathcal L_H(u,\mathbf v;z_t,g_t).
 \label{eq:multi_obj}
\end{equation}
Here $\mathbf v$ contains the remaining planned segments. They may justify
a preparatory first action that makes little immediate progress. Replanning
can replace those segments and undermine the preparation's expected value.

To distinguish continuation changes from prediction error, let $\hat y_{\rm plan}$ be the final state predicted by the original plan.
After executing its first segment, predicting the same continuation from the
observed midpoint gives $\hat y_{\rm keep}$; predicting the new continuation
gives $\hat y_{\rm new}$. All states here are represented in the high-level
goal space. The triangle inequality gives
\begin{equation}
\begin{aligned}
 \|y_{\rm real}-\hat y_{\rm plan}\|_2 \le {}&
 \underbrace{\|y_{\rm real}-\hat y_{\rm new}\|_2
 +\|\hat y_{\rm keep}-\hat y_{\rm plan}\|_2}_{\text{prediction and rollout error}}\\
 &+\underbrace{\|\hat y_{\rm new}-\hat y_{\rm keep}\|_2}_{\text{change caused by replacing the continuation}}.
\end{aligned}
\label{eq:mismatch_decomp}
\end{equation}
The last term compares continuations from the same observed state and can
be nonzero under an unchanged subgoal. The bound describes divergence,
without assigning causal shares to task failure or implying that every
continuation change is harmful.

\paragraph{Evaluate the Segment That Will Be Executed.}
SHSE aligns the planning horizon with the execution commitment ($H=k$),
using one executable segment in our formulation. It predicts that segment's
endpoint and evaluates it directly in the high-level goal space:
\begin{equation}
 \hat z_{t+1}(u)=F(z_t,u),\qquad
 u_t^\star\approx\mathop{\arg\min}_{u}
 \big\|E(\hat z_{t+1}(u))-g_t\big\|_2^2.
 \label{eq:shse}
\end{equation}
The predictor $F$ estimates the segment's outcome; $E$ maps it into the
subgoal representation. This objective removes the unexecuted tail from
the current search. Prediction error remains, and tasks requiring extended
preparation may still benefit from a longer horizon.

\begin{figure}[!htbp]
\centering
\includegraphics[width=\linewidth]{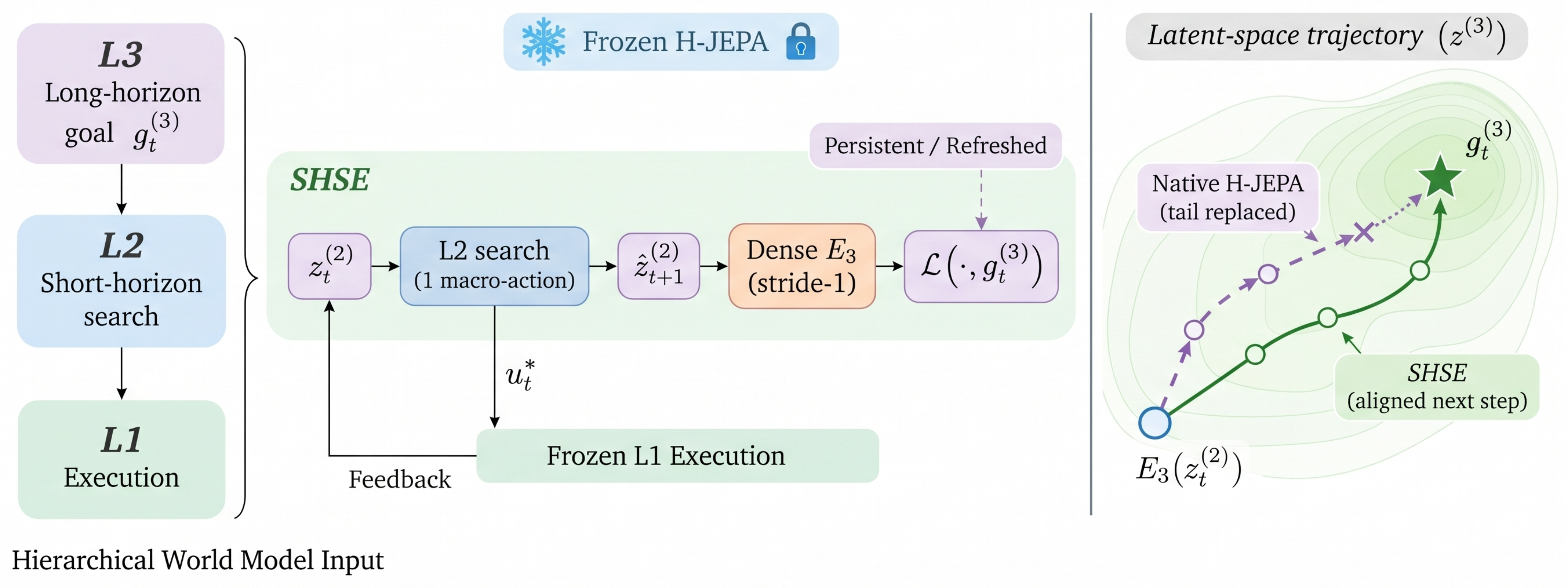}
\caption{SHSE planning and execution. A high-level subgoal guides the search
for the next segment. The world model predicts its endpoint, the goal-space
mapping supports evaluation, and the controller executes the selected request.
New observations update the next solve; target updates follow a separate schedule.}
\label{fig:interface}
\end{figure}

\paragraph{Execute, Observe, and Revise.}
The existing controller executes the selected segment and endpoint request.
The next solve uses a new observation, while its target persists or refreshes
(Figure~\ref{fig:interface}). This design requires the short endpoint to be
meaningfully comparable to the guiding subgoal.

\subsection{Integration with Hierarchical World Models}
\label{sec:instantiation}

\paragraph{Connecting Guidance, Prediction, and Control.}
SHSE requires a world model that can predict the outcome of an action segment,
a mapping of that outcome into the high-level goal space, and a controller
that can execute the selected request. We instantiate these roles using the pretrained encoders, predictors,
and controller of H-JEPA~\cite{hjepa}. All model weights remain fixed;
adapting the interface to other architectures requires checking that they
provide compatible endpoint and goal representations.

\paragraph{Making Short Outcomes Visible to Goal Evaluation.}
A hierarchy may normally expose only temporally spaced predictions to its
high-level evaluator. Shortening the search can then remove the executable
endpoint from the evaluator's input. SHSE retains that endpoint explicitly:
\begin{equation}
 \Pi([z_t,\hat z_{t+1}])=[E(z_t),E(\hat z_{t+1})].
 \label{eq:denseprojection}
\end{equation}
Here $\Pi$ denotes dense endpoint projection: both the current state and the
next predicted endpoint are represented in goal space. The evaluated encoder supports this mapping without new weights. The
intermediate solve preserves the guiding subgoal and the controller's usual
request interface.

\begin{figure}[!htbp]
\centering
\includegraphics[width=\linewidth]{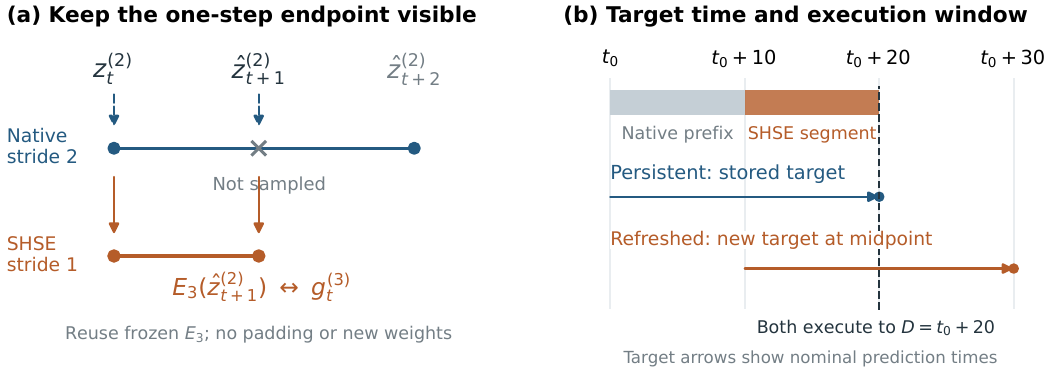}
\caption{Independent choices in SHSE. Endpoint projection makes a short
prediction available for high-level evaluation. Target persistence and refresh
change the guidance used for the next solve, while the execution deadline
remains fixed.}
\label{fig:projectiontiming}
\end{figure}

\paragraph{Separating Target Updates from Route Updates.}
The target refresh interval $T_g$ is specified independently of $H$.
Persistent SHSE reuses the stored high-level subgoal within a bounded execution
window; refreshed SHSE obtains a new subgoal from the current observation.
Both variants replan the next segment from feedback and respect the same
window deadline $D$. Refreshing a target does not extend execution time,
even when the new target represents a more distant predicted outcome
(Figure~\ref{fig:projectiontiming}). This separates target stability from planning length.

\paragraph{Implementation within an Existing Planner.}
The evaluated interface follows the host planner's execution windows. Native
planning supplies the first segment and a subgoal; at an eligible midpoint,
SHSE selects the remaining segment using either the stored or refreshed target.
The controller then executes it with its existing feedback rules. If no valid
generated subgoal or execution window is available, the native planner handles
the call. 

For paired evaluation, a wrapper computes the native and SHSE alternatives
while restoring the planner state around the alternative solve. The selected
branch determines the executed actions. This gives controlled comparisons,
but its combined runtime is not a standalone deployment latency measurement.

\section{Experimental Evaluation}
\label{sec:experiments}
We evaluate whether SHSE improves complete-task performance and whether its
design choices support the intended planning behavior. Section~\ref{sec:setup}
introduces the environments and evaluation protocol;
Section~\ref{sec:mainresults} reports the main comparisons; and
Section~\ref{sec:interfacecontrols} presents ablations, execution analysis,
and controlled continuation diagnostics.

\subsection{Experimental Setup}
\label{sec:setup}
We evaluate visual navigation in AntMaze and FourRoom using the benchmark
settings of H-JEPA and HWM~\cite{hjepa,hwm}, and contact-rich manipulation
in Push-T~\cite{diffusion,hjepa}. The evaluations use pretrained models from
three random seeds. Success means reaching the task's goal within its prescribed interaction
budget, following the original environment-specific criteria.

Paired methods share initial task states, pretrained models, solver settings,
and planner randomization. Both SHSE variants are evaluated throughout.
FourRoom and Push-T use the fixed interface without tuning or outcome-based
variant selection. Our main comparator is the locally reproduced native
H-JEPA planner; published results provide additional context.

We report success rates, paired differences, and unadjusted 95\% task-cluster
bootstrap intervals. AntMaze and FourRoom resample tasks while retaining the
three models within each task; Push-T resamples source episodes to account
for overlapping task windows. Under adjustment for the primary comparisons,
the FourRoom lower bounds reach zero, while the two original primary local
contrasts in Section~\ref{sec:continuation} remain positive. A rescue denotes
a native failure changed to success; a loss denotes the reverse.

\subsection{Main Experiments}\label{sec:mainresults}
\begin{figure}[!htbp]
\centering
\includegraphics[width=\linewidth]{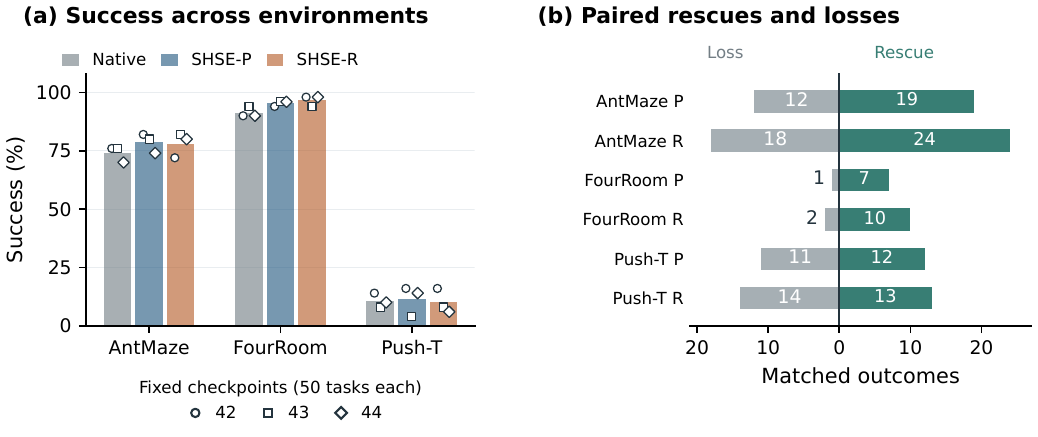}
\caption{Full-task performance. (a) Success over 150 outcomes per bar;
markers show the three model seeds on the same 50 tasks. (b) Matched
losses extend left and rescues right; labels give matched outcome counts.
P/R: persistent/refreshed SHSE.}
\label{fig:mainresults}
\end{figure}

SHSE's gains concentrate in navigation (Table~\ref{tab:main};
Figure~\ref{fig:mainresults}). Persistent SHSE gains +4.67 pp on AntMaze,
with positive differences on all three model seeds, although its paired
interval includes zero. On FourRoom, refreshed SHSE gains +5.33 pp, and both
variants' unadjusted paired intervals exclude zero. Push-T's nearly balanced rescues
and losses establish no net benefit: changing individual outcomes does not
ensure higher aggregate success.

\begin{table}[!htbp]
\centering\small
\setlength{\tabcolsep}{3pt}
\caption{Full-task success and paired differences from our locally reproduced
native H-JEPA baseline (pp). All local evaluations use 50 official tasks
across three random seeds (150 paired outcomes); R/L: rescues/losses.
Bold marks the best local success per environment.}
\label{tab:main}
\begin{tabular}{@{}lrrrr@{}}
\toprule
Method & Success (\%) & $\Delta$ (pp) & 95\% CI (pp) & R/L\\
\midrule
\multicolumn{5}{@{}l}{\textit{AntMaze}}\\
LeWM~\cite{lewm} (reproduced) & $18.0 \pm 3.5$ & -- & -- & --\\
HWM L3~\cite{hwm} (reproduced) & $38.7 \pm 3.5$ & -- & -- & --\\
H-JEPA (native, local repro.) & 74.00 & -- & -- & --\\
SHSE (persistent) & \textbf{78.67} & $+4.67$ & $[-2.00,+11.33]$ & 19/12\\
SHSE (refreshed) & 78.00 & $+4.00$ & $[-4.67,+12.67]$ & 24/18\\
\midrule
\multicolumn{5}{@{}l}{\textit{FourRoom}}\\
H-JEPA (native, local repro.) & 91.33 & -- & -- & --\\
SHSE (persistent) & 95.33 & $+4.00$ & $[+0.67,+7.33]$ & 7/1\\
SHSE (refreshed) & \textbf{96.67} & $+5.33$ & $[+1.33,+10.00]$ & 10/2\\
\midrule
\multicolumn{5}{@{}l}{\textit{Push-T}}\\
H-JEPA (native, local repro.) & 10.67 & -- & -- & --\\
SHSE (persistent) & \textbf{11.33} & $+0.67$ & $[-7.55,+7.64]$ & 12/11\\
SHSE (refreshed) & 10.00 & $-0.67$ & $[-7.34,+5.07]$ & 13/14\\
\bottomrule
\end{tabular}

\end{table}

\subsection{Ablation Studies and Discussion}
\label{sec:interfacecontrols}
Controlled AntMaze comparisons examine how high-level direction, intermediate
planning horizon, and target stability shape closed-loop execution
(Table~\ref{tab:ablations}), using shared tasks and model seeds.

\subsubsection{High-Level Guidance.}
The skip control bypasses intermediate planning and gives the controller the
true task goal at the intervention point. The local-waypoint control instead
plans a short segment toward a waypoint from the current native prediction,
using the intermediate representation for evaluation. Refreshed SHSE is the
reference because this waypoint comes from the current plan. These controls
compare alternative ways of providing direction to the immediate solve.

\begin{table}[!htbp]
\centering\footnotesize
\setlength{\tabcolsep}{2.7pt}
\caption{Ten AntMaze configurations, 150 outcomes each. Differences are
variant minus the block's reference, with paired 95\% intervals. Plan codes give horizon/projection: O = ordinary, D = dense,
W = intermediate waypoint cost. P/R: persistent/refreshed. Dashes mark references; bold marks the best
success per block.}
\label{tab:ablations}
\begin{tabular}{@{}lllrrr@{}}
\toprule
Variant & Plan & Target & Success (\%) & $\Delta$ (pp) & 95\% CI (pp)\\
\midrule
\multicolumn{6}{@{}l}{\textit{Core configurations: reference native}}\\
H-JEPA (native, local repro.) & 2/O & Native & 74.00 & -- & --\\
SHSE (persistent) & 1/D & Persist & \textbf{78.67} & $+4.67$ & $[-2.00,+11.33]$\\
SHSE (refreshed) & 1/D & Refresh & 78.00 & $+4.00$ & $[-4.67,+12.67]$\\
\midrule
\multicolumn{6}{@{}l}{\textit{(a) Interface controls: reference SHSE-R}}\\
Midpoint skip & Skip & True goal & 33.33 & $-44.67$ & $[-55.33,-34.00]$\\
Local waypoint & 1/W & Native pred. & \textbf{71.33} & $-6.67$ & $[-17.33,+4.00]$\\
\midrule
\multicolumn{6}{@{}l}{\textit{(b) Combined interface: reference native}}\\
Long refreshed rerun & 2/O & Refresh & \textbf{72.00} & $-2.00$ & $[-12.00,+8.00]$\\
Long persistent & 2/O & Persist & 66.00 & $-8.00$ & $[-18.00,+1.33]$\\
\midrule
\multicolumn{6}{@{}l}{\textit{(c) Target release: reference SHSE-P}}\\
Residual release & 1/D & Adaptive & 74.00 & $-4.67$ & $[-12.00,+2.00]$\\
Single release & 1/D & Adaptive & 72.67 & $-6.00$ & $[-12.67,+0.67]$\\
Progress-gated release & 1/D & Adaptive & \textbf{74.67} & $-4.00$ & $[-9.33,+0.67]$\\
\bottomrule
\end{tabular}

\end{table}
The skip replacement loses 44.67 pp relative to refreshed SHSE
(Figure~\ref{fig:ablations}b), supporting an explicit guided solve across the
joint routing, goal-source, and solve changes. The closer waypoint control remains below SHSE
in aggregate, but its paired interval includes zero and it wins on one model seed: upper-level scoring has model-dependent value.

\subsubsection{Planning Horizon.}

Averaged across target policies, the short/dense configuration improves success
by +9.33 pp over long planning with ordinary projection
(95\% CI \ShortEffectCI; Figure~\ref{fig:ablations}a). This comparison jointly changes the planning horizon,
projection, and search dimension. Long/refreshed performs another planning and control search under the current
target; native executes
its first solve. Their difference is uncertain (Table~\ref{tab:ablations}).

Extending short search to window starts gives continuous persistent SHSE
74.67\% success, versus 78.67\% for alternating SHSE and 74.00\% for native
planning ($-4.00$~pp relative to alternating, 95\% task-cluster CI
$[-12.67, +4.67]$).
The alternating schedule remains the default: continuous execution offers no
established gain, although one model seed favors it and the comparison couples
start-point coverage with the remaining target horizon.

\subsubsection{Target Stability and Refresh.}
\begin{figure}[!htbp]
\centering
\includegraphics[width=\linewidth]{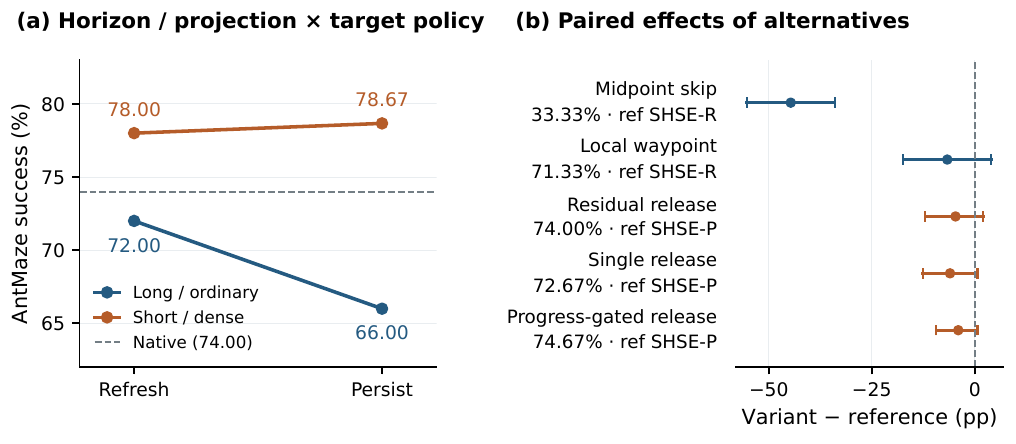}
\caption{AntMaze design comparisons. (a) Horizon/projection and target
policy: the interaction is +6.67 pp, 95\% CI $[-4.00,+18.00]$. (b) Alternatives
relative to SHSE-R (interface) or SHSE-P (release). Bars show paired-difference
95\% intervals, not absolute-success uncertainty.}
\label{fig:ablations}
\end{figure}

Target persistence has different point effects across configurations. With
long/ordinary planning it lowers success to 66.00\%; with short/dense it
reaches the highest observed success, 78.67\% (Figure~\ref{fig:ablations}a).
A fixed mid-window target may be harder to reconcile with two-segment
optimization than with a solve focused on the executable endpoint. The
interaction interval includes zero; the continuation diagnostics below directly
test continuation choices. The short interface shows no clear aggregate
preference between persistence and refresh.

\subsubsection{Adaptive Target Release.}
The residual rule releases the stored target when observed prediction error
exceeds the movement anticipated by the model. Repeated release checks every
eligible midpoint; single release checks only the first one. A progress-gated
variant additionally requires a lack of improvement toward the stored target.
The controller follows native actions after release and persistent SHSE
otherwise. These rules use no outcome-fitted threshold.

Residual-based release provides no established improvement over persistence
(Table~\ref{tab:ablations}; Figure~\ref{fig:ablations}b). All three point
estimates favor persistent SHSE, but their paired intervals include zero.
Tracking residuals alone therefore do not supply a demonstrated rule for
deciding when to replace the stored target.

\subsubsection{Execution Behavior and Tracking.}
\label{sec:execution}
\begin{figure}[!htbp]
\centering
\includegraphics[width=\linewidth]{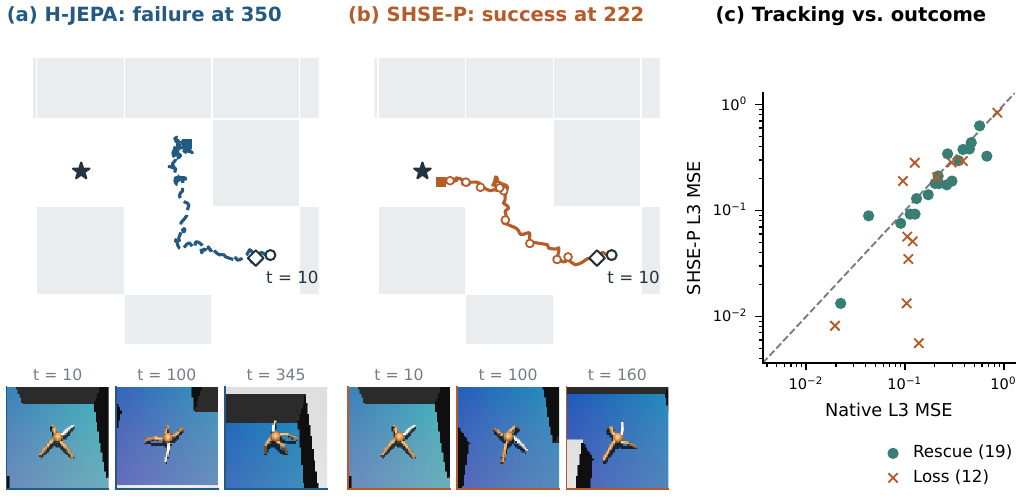}
\caption{Execution and tracking. (a,b) One matched AntMaze rescue. Diamonds: shared prefix ends at $t=10$; open orange
circles: subsequent SHSE calls; stars: goal; squares: final states. Original
observations retain their times; SHSE's $t=160$ frame precedes success at 222.
(c) All 19 rescues and 12 losses: goal-space MSE to the stored target at the first
intervention's deadline, on log scales. Below diagonal: lower SHSE error.}
\label{fig:cases}
\end{figure}
SHSE changes actions in every evaluated episode. In the matched AntMaze rescue
(Figure~\ref{fig:cases}a,b), both methods share the first ten steps. Native
planning then fails to enter the leftward corridor toward the goal before
the 350-step budget expires, whereas persistent SHSE follows it and succeeds
at step 222. Paired losses appear in Figure~\ref{fig:mainresults}b.

Better latent tracking does not ensure task completion. Persistent SHSE
reduces goal-space error to the stored target in 16 of 19 rescues and 10 of 12 losses
(Figure~\ref{fig:cases}c). Alignment improves in both outcome groups, so
this local proxy cannot explain which episodes succeed. Complete-task success
must be assessed alongside tracking and local progress.

Mean AntMaze paired-wrapper runtimes are similar across policies (native
471.1~s, persistent 470.1~s, refreshed 469.4~s per episode); because the wrapper
evaluates both branches with shared overhead, these timings do not measure
standalone deployment latency.

\subsubsection{Continuation Replacement under Replanning.}
\label{sec:continuation}
The AntMaze ablations favor short planning with dense endpoint projection,
but do not separate optimization difficulty from continuation replacement
(Eq.~\eqref{eq:mismatch_decomp}). We therefore compare local interventions
from shared states and, where required, identical executed prefixes.

\paragraph{Controlled Comparisons.}
\label{sec:diag_protocol}

Across all 50 AntMaze tasks and three model seeds, we extract two eligible
states per native trajectory, one early and one later in execution. Each has
a valid generated subgoal and sufficient remaining execution time, yielding
300 states nested in 50 task clusters. From each frozen state $s_0$, one-step and two-step
segment planners share the same high-level target, dense endpoint projection, and initial
first-segment candidates, isolating horizon and continuation effects from
projection stride:
\begin{itemize}
  \item \textbf{H1R} executes the one-step plan ($H=1$) for ten steps, then
  applies native refresh for steps 10--20.

  \item \textbf{H2R} executes the first ten-step segment of the two-step plan
  ($H=2$), then applies the same native refresh rule from the resulting state.

  \item \textbf{H2+} (compute control, 60 matched states across 10 tasks)
  continues optimizing the same H2 candidates with additional updates before applying the same refresh rule as H2R.

  \item \textbf{H2T} (counterfactual probe) shares H2R's exact ten-step
  physical prefix, then passes the original second-segment predicted state and
  macro-action request to the controller from the real midpoint observation.

  \item \textbf{H2F} (fixed-target replanning control, 900 branch outcomes
  across all 300 states and 50 task clusters) shares H2's ten-step prefix,
  keeps the original high-level target and $t_0+20$ deadline, and re-solves one
  remaining action segment with dense projection initialized from the original H2
  candidate tails with a fresh optimizer.
\end{itemize}

We evaluate twenty-step local traversable progress in maze cells,
\begin{equation}
  P_{20} =
  d(x_0, g_{\mathrm{task}}) - d(x_{20}, g_{\mathrm{task}}),
  \label{eq:localprogress}
\end{equation}
where $x_0$ and $x_{20}$ are the initial and final positions,
$g_{\mathrm{task}}$ is the task goal, and $d$ is the shortest traversable
distance on a collision-checked four-neighbor maze graph. Distance becomes
zero on success; physical coordinates enter only this offline metric. Paired
differences are averaged within each task across states and model seeds and
evaluated using task-cluster bootstrap intervals, alongside a
prespecified $0.25$-cell geometric reference.

\begin{figure}[!htbp]
\centering
\includegraphics[width=\linewidth]{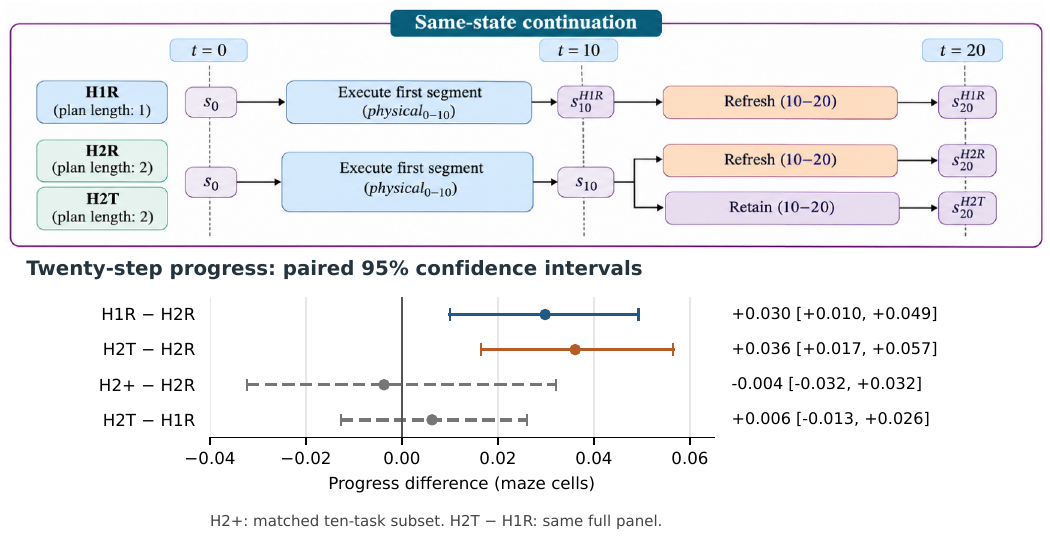}
\caption{Initial continuation panel and paired local effects. H2R/H2T share their
first ten steps. All intervals are paired 95\% task-cluster intervals.
The H2+ contrast uses its matched ten-task subset; the other three contrasts
use the full panel.}
\label{fig:continuation}
\end{figure}

Figure~\ref{fig:continuation} and Table~\ref{tab:continuation} report the
controlled comparisons.

\paragraph{Planning Horizon and Additional Optimization.}
Under identical dense projection and refresh rules, H1R exceeds H2R by
$+0.030$ cells (95\% CI $[+0.010, +0.049]$), with positive point estimates on
all three model seeds. Additional optimization on the 60-state matched subset
(H2+) does not establish a gain over matched H2R ($-0.004$ cells, 95\% CI
$[-0.032, +0.032]$), weakening insufficient optimization as the sole
explanation for H2R's deficit on this subset.

\begin{table}[!htbp]
\centering\small
\setlength{\tabcolsep}{3pt}
\caption{Mean twenty-step progress (maze cells), rounded to three decimals.
Model seeds A--C each contribute 100 full-panel and 20 subset states. H2+ differences
use matched subset H2R, not full-panel H2R.}
\label{tab:continuation}
\begin{tabular}{@{}lrrrrrr@{}}
\toprule
& \multicolumn{3}{c}{\shortstack{Full panel\\300 states / 50 tasks}} & \multicolumn{3}{c}{\shortstack{Compute subset\\60 states / 10 tasks}}\\
\cmidrule(lr){2-4}\cmidrule(l){5-7}
Model seed & H1R & H2R & H2T & H2+ & Matched H2R & $\Delta$\\
\midrule
A & 0.235 & 0.201 & 0.231 & 0.185 & 0.198 & $-0.013$\\
B & 0.218 & 0.207 & 0.236 & 0.168 & 0.191 & $-0.023$\\
C & 0.242 & 0.197 & 0.246 & 0.172 & 0.147 & $+0.025$\\
Mean & 0.232 & 0.202 & 0.238 & 0.175 & 0.179 & $-0.004$\\
\bottomrule
\end{tabular}

\end{table}

\paragraph{Retaining the Original Continuation.}
After an identical ten-step physical prefix, retaining the original
second-segment request in H2T improves twenty-step progress over native refresh
H2R by $+0.036$ cells (95\% task-cluster CI $[+0.016, +0.056]$ under the
follow-up resampling; the corresponding interval in
Figure~\ref{fig:continuation} is $[+0.017, +0.057]$).
H2T shows no established difference from H1R ($+0.006$ cells, 95\% CI
$[-0.013, +0.026]$). At ten steps, H1R already leads H2R by $+0.021$ cells
(95\% CI $[+0.006, +0.036]$), and in 33 of 300 states the shared H2 prefix
trails H1R at step 10 before H2T overtakes it at step 20 while H2R remains
behind, illustrating how a multi-step plan can lose local progress when its
continuation is replaced.

\paragraph{Fixed-Target Replanning and Metric Sensitivity.}
Comparing H2T against the fixed-target replanning control H2F yields $+0.013$
cells (95\% CI $[-0.0002,\allowbreak +0.0271]$), positive on all three model seeds (near
zero for one model seed). Because this interval includes zero, an independent
advantage of retaining the original request over fixed-target replanning is not
established (nor is equivalence implied), and the auxiliary H2F minus H2R
contrast ($+0.023$ cells) jointly varies target handling, remaining horizon,
projection, and initialization. Post-hoc checks on eight-neighbor
($+0.030$/\allowbreak$+0.036$ cells) and corner-visibility ($+0.022$/\allowbreak$+0.029$ cells) maze
graphs preserve positive H1R$-$H2R and H2T$-$H2R effects on every model seed.
Nevertheless, all local effects remain below the $0.25$-cell reference, H2T
retains predicted-state and macro-action requests jointly, and twenty-step
local progress does not by itself establish the mechanism of 350-step full-task
gains.

\FloatBarrier
\section{Conclusion and Limitations}
SHSE focuses intermediate planning on the next executable segment while
preserving high-level goal guidance. By evaluating short-horizon predicted
outcomes against high-level subgoals, SHSE separates local route replanning
from high-level target updating, allowing execution to adapt to new
observations while maintaining long-horizon direction. The method reuses the
pretrained hierarchical world model without additional training. Multi-task
evaluations demonstrate improvements in navigation performance. Ablation
studies support the combined short-horizon and dense-projection design,
while controlled continuation interventions reveal how continuation
replacement can affect local execution progress.

SHSE achieves positive performance gains in visual navigation, while Push-T
shows no established net benefit. Full-task ablations examine the combined
effects of planning horizon, projection, and search dimension. Controlled
continuation interventions further demonstrate the impact of continuation
replacement on short-term execution progress, while its relationship with
long-horizon task success remains an open question. Future work will extend
SHSE to other hierarchical world models and investigate when short-horizon
goal-directed evaluation best supports long-horizon execution.

\begin{credits}
\subsubsection{\discintname}
The authors have no competing interests to declare that are relevant to the
content of this article.
\end{credits}

\bibliographystyle{shse-preserve}
\bibliography{references}
\end{document}